\documentclass[10pt,twocolumn,letterpaper]{article}

\usepackage[pagenumbers]{cvpr}      

\usepackage{colortbl,array}
\definecolor{rankbest}{HTML}{F8D7AD}
\definecolor{ranksecond}{HTML}{FFF0BB}
\newcommand{\best}[1]{\cellcolor{rankbest}\textbf{#1}}
\newcommand{\second}[1]{\cellcolor{ranksecond}#1}

\definecolor{cvprblue}{rgb}{0.21,0.49,0.74}
\usepackage[breaklinks,colorlinks,allcolors=cvprblue]{hyperref}

\def\confName{CVPR}
\def\confYear{2027}

\title{CHIME\quad Camera-Controllable Egocentric Interaction Generation via Dynamic Positional Warping}

\author{%
  \normalfont\begin{minipage}[t]{0.97\textwidth}
  \centering
  Zhufeng Xu$^{1,2}$\quad Henglei Lv$^{1,2}$\quad Bailin Deng$^{3}$\quad Yikang Ding$^{4}$\\[3pt]
  Xiaoqiang Liu$^{4}$\quad Guoxin Zhang$^{4}$\quad Hongbo Fu$^{5}$\quad Lin Gao$^{1,2,*}$\\[6pt]
  {\small
  $^{1}$Institute of Computing Technology, Chinese Academy of Sciences\\
  $^{2}$University of Chinese Academy of Sciences\quad $^{3}$Cardiff University\\
  $^{4}$Kling AI\quad $^{*}$Corresponding author: Lin Gao\\
  $^{5}$The Hong Kong University of Science and Technology}
  \end{minipage}%
}

\begin{document}
\twocolumn[{
\renewcommand\twocolumn[1][]{#1}
\maketitle
\begin{center}
\captionsetup{type=figure}
\includegraphics[width=\linewidth]{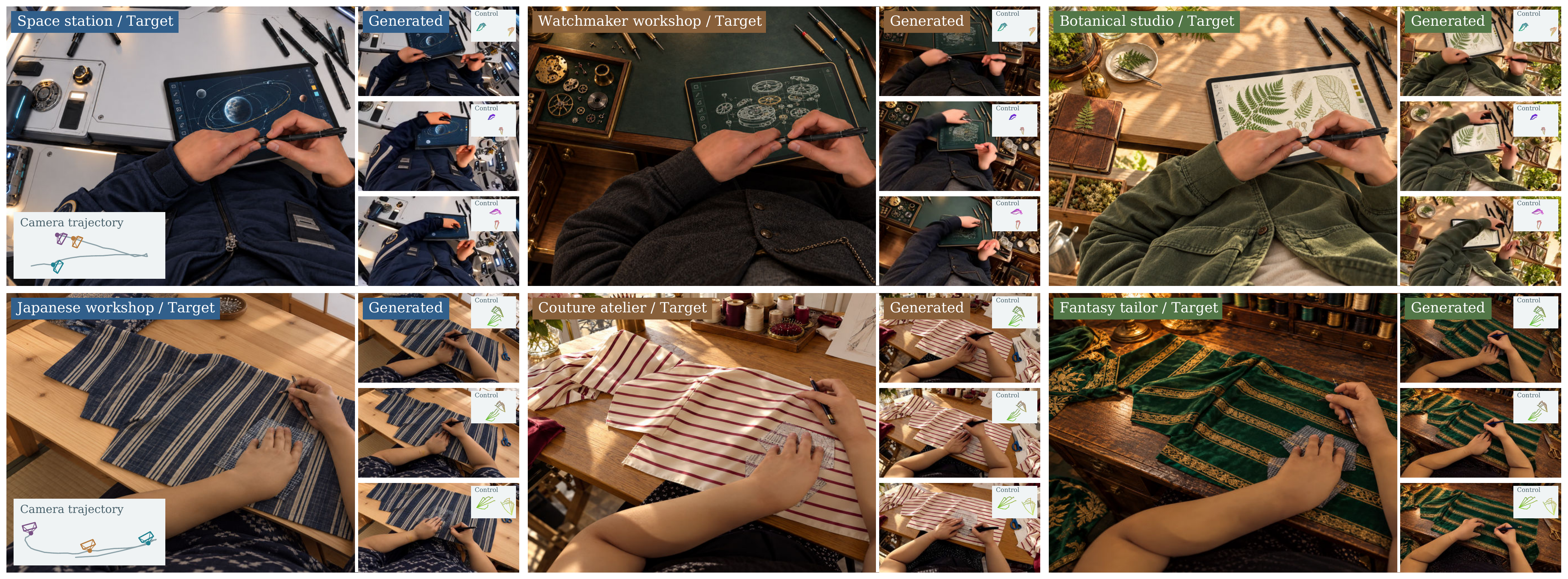}
\caption{\textbf{Egocentric interactions across diverse scenes.} Each row transfers the same hand motion and camera trajectory to three target scenes. Large images show target scenes, and the adjacent frames show generated interactions. Camera insets show the full trajectory with selected poses highlighted. Small control insets visualize the corresponding 3D hand joints, with XYZ coordinates mapped to RGB. The control insets use independent framing.}
\label{fig:chime_teaser}
\end{center}
}]
\begin{abstract}
When an egocentric camera moves as a hand manipulates an object, both motions change where the object appears in the frame. CHIME generates egocentric video from an initial image, 3D hand trajectories, and a target camera path. It expresses hand motion in a common reference frame and predicts how points visible in the initial image move during the interaction. CHIME projects those points into the target view and updates the positional encodings of the reference tokens. This lets the video generator use the initial appearance at locations that account for both scene motion and camera motion. We train the scene predictor and video generator jointly with reconstruction, temporal correspondence, and geometric losses. On EgoVid and EgoDex, CHIME achieves the best paired reconstruction scores, the lowest aligned joint error, and the lowest camera errors among the evaluated methods. In cross-scene transfer, CHIME achieves the lowest hand and rotation errors and ranks second on perceptual video quality. In free-camera generation, it follows new camera paths while retaining high agreement with the requested hand motion.
\end{abstract}
    
\section{Introduction}
\label{sec:intro}

In an egocentric video, the hands move objects as the camera moves with the observer. A controllable generator should let a user specify both motions. Given an initial image, for example, the user might transfer an action to another scene or choose a new camera path for the same action. The generator must then infer how the objects in the initial image respond to the hands.

Video diffusion models such as Wan~\cite{wan2025} provide appearance and motion priors for this task. UCM~\cite{xu2026ucm} uses time-aware positional warping to link reference features to their projected locations in the target view. JointControl~\cite{zhang2026jointcontrol} combines sparse 3D joints with occlusion-aware reference features to guide hand-object interactions.

Consider a hand sliding a cup across a table. The target camera determines where a stationary point on the table appears. Locating a point on the cup also requires knowing how far the cup moved. The hand joints give the trajectory of the fingers, leaving the generator to infer which scene points move with the cup. The driving camera can also move, so its motion must be accounted for when interpreting the observed joint positions.

CHIME takes an initial image, 3D hand trajectories, a target camera path, and a text instruction. It first compensates for motion of the driving camera to express the hands in a common reference frame. It then projects the joints into the requested view, where their image coordinates guide the video generator.

A spatial Transformer uses the initial image and hand trajectories to predict a displacement for each reference scene point. CHIME projects the displaced points into the target view and uses the projected locations to update the positional encodings of reference tokens. The video generator can thus attend to the original appearance at positions that reflect the motion of the scene. We supervise the displacement field with temporal correspondences and geometric losses and evaluate the model on self-reconstruction, cross-scene transfer, and generation under new camera trajectories on EgoVid and EgoDex.
CHIME makes three contributions:
\begin{itemize}
    \item We develop a geometry-based framework that combines camera-compensated hand trajectories with a separately specified target camera for egocentric interaction generation.
    \item We introduce a hand-conditioned scene-motion Transformer that predicts spatial displacements from the initial image, with intermediate correspondence and geometric supervision.
    \item We integrate the predicted displacements into camera-aware positional warping, allowing reference appearance to follow scene motion through its attention coordinates.
\end{itemize}

\section{Related Work}
\label{sec:related_work}

\paragraph{Camera control and geometric scene memory.}
Camera-controlled generation relates content across changing viewpoints. MotionCtrl~\cite{motionctrl} separates camera and object motion controls, while CameraCtrl~\cite{cameractrl} encodes camera geometry with Pl\"ucker rays. CameraCtrl II~\cite{cameractrl2} extends dynamic scene exploration to larger camera movements. ReCamMaster~\cite{recammaster} re-renders a source video's dynamics along a new camera path, and TrajectoryCrafter~\cite{trajectorycrafter} combines source video with point-cloud renders. Geometric memory supports consistency across views. GEN3C~\cite{gen3c} renders a depth-derived 3D cache, while VMem~\cite{vmem} retrieves past observations through surfel-indexed memory.

Several methods encode camera geometry directly in attention. PRoPE~\cite{prope} encodes relative camera geometry, and UCPE~\cite{ucpe} combines relative rays with absolute orientation while accounting for intrinsics and lens distortion. PE-Field 4D~\cite{pefield4d} projects context-token positions into target views and uses depth to resolve ambiguities. UCM~\cite{xu2026ucm} uses time-aware positional warping for both camera control and memory. CHIME extends this warping by predicting how the hands displace scene points before camera projection. The same predicted displacement can then be projected along different camera paths.

\paragraph{Hand-controlled egocentric generation.}
CosHand~\cite{coshand} predicts a future image from a desired hand interaction, while InterDyn~\cite{interdyn} generates video from a driving actor or object. JointControl~\cite{zhang2026jointcontrol} combines sparse 3D joints with occlusion-aware reference features. Hand2World~\cite{hand2world} uses projected meshes and camera embeddings for free-space gesture control and autoregressive synthesis. Generated Reality~\cite{generatedreality} conditions a causal interactive system on tracked head and hand poses. HandsOnWorld~\cite{handsonworld} supports unconstrained recordings through monocular annotation and a world-frame Pl\"ucker Hand Map. CHIME models the surrounding scene's response to the hands, with the target camera specified separately.

\paragraph{Interaction structure and evolving scene representations.}
Wan-Move~\cite{wanmove} transports first-frame latent features along point trajectories, and Mask2IV~\cite{mask2iv} uses actor and object mask trajectories. EgoHOI~\cite{egohoi} distills geometric and kinematic priors into interaction embeddings. CoInteract~\cite{cointeract} trains RGB and human-object structure branches jointly. At inference, CHIME estimates a scene displacement field from the initial image and hand motion and uses it to update attention coordinates. The user supplies no separate trajectory for each manipulated object.

Persistent representations maintain scene state over generation steps. EgoSim~\cite{egosim} combines geometry-aware observations with interaction-aware world-state updates. EgoGenesis~\cite{egogenesis} uses anchored projective memory and camera-aware Action-3D RoPE. E$^3$C~\cite{e3c} renders a semi-dense, feature-augmented point memory into target views and supplies separate ego-exo pose controls. CHIME follows interaction-induced motion through displaced points anchored to the initial image.

\section{Method}
\label{sec:method}

\begin{figure*}[t]
    \centering
    \includegraphics[width=\textwidth]{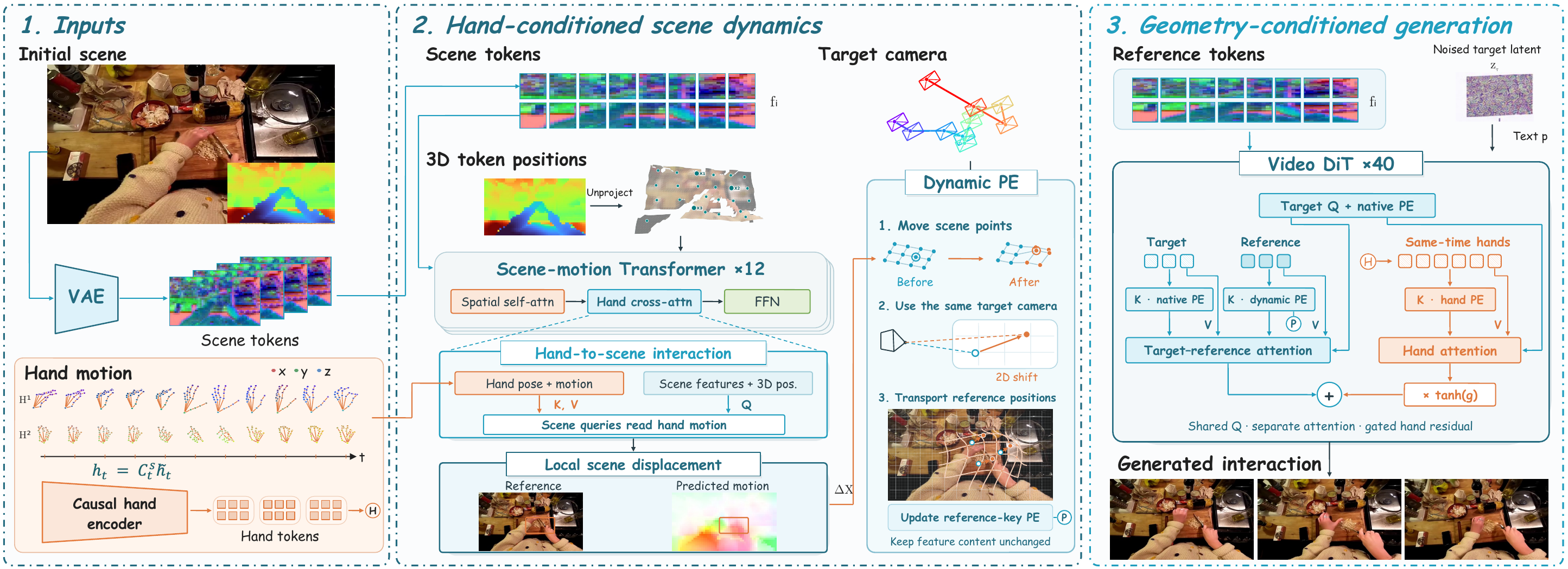}
    \caption{\textbf{Overview of CHIME.} Initial-scene features and camera-compensated hand trajectories condition a scene-motion Transformer. Predicted 3D displacements refine the reference-token positions through projection into the target camera. The video generator combines reference appearance at these updated positions with geometrically encoded hand tokens. Motion fields and grid deformations illustrate the positional update.}
    \label{fig:chime_method}
\end{figure*}

CHIME takes an initial image $I_0$, a hand trajectory $H$, a target camera trajectory $C$, and a text instruction $p$ (Fig.~\ref{fig:chime_method}). The scene predictor uses hand positions in the reference frame. The video generator also uses the positions projected into the target view.

\subsection{Hand and Camera Conditioning}
\label{sec:reference_geometry}

We use the first camera frame as the reference coordinate system. Let $C_t^s$ map points from the driving camera at time $t$ into this reference frame. A joint observed at camera-space position $\widetilde{\mathbf h}_{t,j}$ is represented as
\begin{equation}
 \mathbf h_{t,j}=C_t^s\widetilde{\mathbf h}_{t,j},
 \label{eq:hand_compensation}
\end{equation}
where we use homogeneous coordinates and $j$ indexes the 42 joints of the two hands. For cross-scene transfer, we place the hands in this reference frame before projecting them into the target view.

Let $C_t$ denote the requested camera-to-reference transformation and $K_t$ its intrinsics. A reference point $\mathbf X$ projects to
\begin{equation}
 \Pi_t(\mathbf X)=\pi\!\left(K_t C_t^{-1}\mathbf X\right),
 \label{eq:target_projection}
\end{equation}
where $\pi$ divides by the camera-space depth. We estimate depth $D_0$ from $I_0$ with DA3~\cite{da3} and back-project the centers $\mathbf u_i$ of the scene-token grid as
\begin{equation}
 \mathbf X_i=C_0\!\left(D_0(\mathbf u_i)K_0^{-1}\overline{\mathbf u}_i\right).
\end{equation}
Driving-sequence calibration scales hands and camera translations together before target-camera substitution. Cross-scene generation uses separately estimated target depth and resized driving intrinsics.

The video generator is Wan2.1-I2V-14B~\cite{wan2025} with UCM-style geometric reference conditioning~\cite{xu2026ucm}. We encode the initial image separately from the target video and use its latent and mask as the clean image condition. To obtain the scene predictor's spatial tokens $\mathbf f_i$, we apply the backbone's patch embedding to the clean condition with the noisy-video input set to zero.

\label{sec:hand_conditioning}

At the input frame rate, we describe each joint by its position in the reference frame, its offset from the corresponding wrist $w(j)$, and its displacement over a fixed interval:
\begin{equation}
 \mathbf a_{t,j}=\left[\mathbf h_{t,j},\;
 \mathbf h_{t,j}-\mathbf h_{t,w(j)},\;
 \mathbf h_{t,j}-\mathbf h_{t-\delta,j}\right].
\end{equation}
A shared multilayer perceptron encodes these quantities together with joint identity and target-view inverse depth, giving
\begin{equation}
 \mathbf e_{t,j}=\phi(\mathbf a_{t,j})+\mathbf b_j+
 \psi\!\left(\log(1+\rho_{t,j})\right),
\end{equation}
where $\rho_{t,j}$ is the clipped reciprocal depth of $C_t^{-1}\mathbf h_{t,j}$. Invalid joints are masked, and wrist-relative articulation requires a valid wrist.

To match the temporal compression of the video VAE, we retain the first hand feature and average valid encoded features over each subsequent group of four input frames. A residual causal temporal convolution then aggregates recent hand features before projection to the backbone width. Joint positions used for geometric projection are pooled over the same groups, and camera poses are sampled at the group endpoints. This gives each latent time a set of 42 hand tokens and a matching target-view projection.

The projected joints define hand positional coordinates $(t,v_{t,j}/s,u_{t,j}/s)$, where $(u_{t,j},v_{t,j})=\Pi_t(\mathbf h_{t,j})$ on the temporally aligned grid and $s$ is the image-to-token spatial stride. These coordinates enter rotary positional encoding (RoPE). At each Transformer block, video queries attend to hand keys and values through a dedicated gated branch,
\begin{equation}
 \Delta\mathbf z_t^h=\tanh(g)W_o^h\,
 \operatorname{Attn}\!\left(\mathcal R(\mathbf q_t),
 \mathcal R(\mathbf k_t^h),\mathbf v_t^h\right).
 \label{eq:hand_attention}
\end{equation}
Here $\mathcal R$ applies RoPE at the respective video or projected hand coordinates. The branch reuses video queries and learns separate, factorized hand projections. Attention is restricted to valid, in-frame joints at the same latent time. Its output is added to backbone attention through a learned gate initialized near zero.

\subsection{Scene Motion and Dynamic Positional Warping}
\label{sec:scene_prediction}

A spatial Transformer predicts a displacement for each reference scene point. Its inputs are the clean spatial tokens $\{\mathbf f_i\}$, their 3D positions $\{\mathbf X_i\}$, and the hand condition. Let $d$ be the median valid reference depth. The scene and hand inputs are
\begin{align}
 \mathbf s_i&=W_s\operatorname{LN}(\mathbf f_i)+\phi_s(\mathbf X_i/d),\\
 \mathbf r_{t,j}&=\phi_h\!\left([\mathbf h_{t,j}/d,
 (\mathbf h_{t,j}-\mathbf h_{0,j})/d,m_{t,j}]\right)+\mathbf b_j^s,
\end{align}
where $m_{t,j}$ denotes joint validity. The predictor encodes displacement from the initial hand pose, while the generator also encodes short-term motion and target-view depth.

Each predictor block applies spatial self-attention over the full scene grid, cross-attention to the current hand tokens, and a feed-forward layer. The 209M-parameter predictor uses 12 blocks of width 1024 and 16 heads. The predictor is evaluated separately at each latent time using the initial scene and the corresponding hand condition.

A linear head produces a raw vector $\mathbf a_{t,i}^s$. We anchor the scene at its initial state and bound displacements relative to scene scale using
\begin{equation}
 \mathbf d_{t,i}=\frac{d}{2}\tanh\!\left(\mathbf a_{t,i}^s-\mathbf a_{0,i}^s\right),
 \qquad \mathbf X_{t,i}=\mathbf X_i+\mathbf d_{t,i}.
 \label{eq:scene_displacement}
\end{equation}
Invalid points and dropped hand conditions use zero displacement. A zero-initialized output head starts training from camera-only reference transport.

\label{sec:dynamic_warp}

For each scene point, the target camera gives a static projection $\mathbf u_{t,i}^{\mathrm{stat}}=\Pi_t(\mathbf X_i)$ and a dynamic projection $\mathbf u_{t,i}^{\mathrm{dyn}}=\Pi_t(\mathbf X_{t,i})$. Their difference gives the projected scene displacement,
\begin{equation}
 \Delta\mathbf u_{t,i}=\mathbf u_{t,i}^{\mathrm{dyn}}-\mathbf u_{t,i}^{\mathrm{stat}}.
\end{equation}
Adding this offset to the camera-warped reference coordinates supplied by UCM gives
\begin{equation}
 \boldsymbol\xi_{t,i}^{\mathrm{dyn}}=
 \boldsymbol\xi_{t,i}^{\mathrm{UCM}}+
 \left(0,\Delta v_{t,i}/s,\Delta u_{t,i}/s\right).
 \label{eq:dynamic_pe}
\end{equation}
We preserve temporal coordinates and add the token-center offset to each head, recovering the original subpatch coordinates at zero motion.

Reference appearance tokens remain on their original grid. Each layer shares their keys and values across target times, using time-specific warped key coordinates. Queries attend to same-time reference tokens, masking out-of-view and behind-camera projections.

\subsection{Training and Inference}
\label{sec:training}

We train by reconstructing egocentric videos from their initial images, hand annotations, and camera trajectories. Let $\mathbf z$ be a target video latent, $\boldsymbol\epsilon\sim\mathcal N(0,I)$, and $\sigma\in(0,1]$. With $\mathbf z_\sigma=(1-\sigma)\mathbf z+\sigma\boldsymbol\epsilon$, the flow-matching objective is
\begin{equation}
 \mathcal L_{\mathrm{flow}}=
 \mathbb E\left[\|v_\theta(\mathbf z_\sigma,\sigma;I_0,H,C,p)
 -(\boldsymbol\epsilon-\mathbf z)\|_2^2\right].
\end{equation}
The loss covers all latent frames, with a separate clean image condition.

Correspondence supervision trains the scene predictor. The recorded camera enters the projection $\Pi_t$, so displacement explains scene motion beyond camera-induced changes. We estimate optical flow directly from the first frame to each sampled target frame, reject correspondences that fail a forward--backward consistency check, and sample the remaining correspondences at scene-token centers. Given a valid correspondence $\widehat{\mathbf u}_{t,i}$, a smooth $L_1$ loss compares it with $\Pi_t(\mathbf X_{t,i})$ after normalization by image width and height.

Correspondence and photometric losses average global and hand-local terms equally. Gaussian hand-local weights use the minimum joint distance over initial and current endpoints, with radius $64W/864$ pixels for image width $W$. Rigidity weights decrease near hands, permitting local deformation.

The photometric loss compares the initial color with the target color sampled at the predicted projection. It uses valid correspondences whose predicted locations lie inside the image. The rigidity loss penalizes changes in distances between neighboring scene points, and the displacement loss penalizes large motion. We normalize the geometry terms by the reference depth scale. The full training loss is
\begin{equation}
 \begin{split}
 \mathcal L={}&\mathcal L_{\mathrm{flow}}+0.1\mathcal L_{\mathrm{corr}}
 +0.02\mathcal L_{\mathrm{photo}}\\
 &+0.01\mathcal L_{\mathrm{rigid}}+0.001\mathcal L_{\mathrm{disp}}.
 \end{split}
\end{equation}
Correspondence targets and future RGB frames are used only to compute training losses. In the 14B configuration, we train rank-32 low-rank adapters in the backbone attention and feed-forward layers, together with the hand encoder, hand attention branches, and scene predictor.

Text and hand conditions are independently dropped during training. Dropping the hand condition also disables predicted scene displacement, keeping its effect consistent across the two pathways. At inference, the image and camera remain fixed across guidance branches. We denote text and motion guidance by $T=w_p$ and $M=w_H$ in experiments. With predictions $v_{\varnothing}$, $v_p$, and $v_{p,H}$ for neither text nor hands, text only, and both conditions, respectively, we use
\begin{equation}
 v_{\mathrm{guided}}=v_{\varnothing}
 +w_p(v_p-v_{\varnothing})+w_H(v_{p,H}-v_p).
\end{equation}

\begin{figure*}[!tp]
    \centering
    \includegraphics[width=\textwidth]{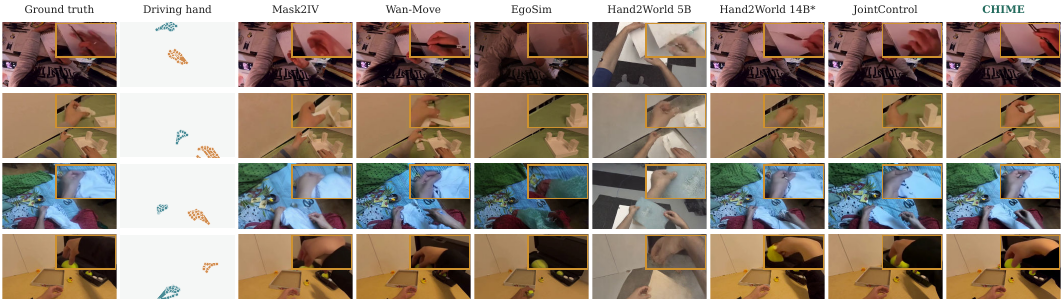}
    \caption{Qualitative self-reconstruction comparisons on EgoVid and EgoDex. Ground-truth frames and the corresponding driving hand joints are shown on the left. The upper-right insets enlarge the same interaction region across methods within each example. $^{*}$Our general-purpose Hand2World-style variant trained on EgoVid.}
    \label{fig:chime_qualitative}

\vspace{2mm}
\begingroup
\captionsetup{type=table}
\centering
\caption{Self-reconstruction on 88 EgoVid clips, including the initial frame. FID and FVD use complete 41-frame sequences. Orange and yellow backgrounds indicate the best and second-best results respectively. $^{*}$Our general-purpose Hand2World-style variant trained on EgoVid.}
\label{tab:selfreconstruction}
\label{tab:hand_accuracy}
\label{tab:mask2iv_reconstruction}
\footnotesize
\setlength{\tabcolsep}{1pt}
\renewcommand{\arraystretch}{1.16}
\begin{tabular}{@{}p{.18\textwidth}*{11}{>{\raggedleft\arraybackslash}p{\dimexpr(.82\textwidth-22\tabcolsep)/11\relax}}@{}}
\toprule
& \multicolumn{3}{c}{Paired quality} & \multicolumn{2}{c}{Distributional quality} & \multicolumn{4}{c}{Hand agreement} & \multicolumn{2}{c}{Camera} \\
\cmidrule(lr){2-4}\cmidrule(lr){5-6}\cmidrule(lr){7-10}\cmidrule(l){11-12}
Method & PSNR $\uparrow$ & SSIM $\uparrow$ & LPIPS $\downarrow$ & FID $\downarrow$ & FVD $\downarrow$ & JPE $\downarrow$ & VPE $\downarrow$ & L2 $\downarrow$ & Cov. $\uparrow$ & Rot. $\downarrow$ & Trans. $\downarrow$ \\
\midrule
Mask2IV & 15.14 & \second{0.425} & 0.418 & 74.78 & 969.60 & 9.93 & 9.42 & 64.55 & 87.12 & 12.65 & 0.12250 \\
Wan-Move & 14.50 & 0.387 & 0.430 & 63.25 & 961.71 & 10.45 & 9.95 & 69.20 & 91.79 & 14.77 & 0.12050 \\
EgoSim & 13.73 & 0.378 & 0.429 & 94.47 & 974.73 & 11.67 & 11.10 & 81.43 & 79.15 & \second{7.43} & 0.84800 \\
Hand2World (5B) & 11.86 & 0.373 & 0.653 & 194.59 & 2755.62 & 10.45 & 9.90 & \best{36.43} & 93.17 & 14.82 & 0.11720 \\
Hand2World$^{*}$ (14B) & \second{15.59} & 0.414 & \second{0.364} & 89.39 & 832.02 & 10.57 & 10.02 & 74.20 & 80.39 & 8.17 & \second{0.08500} \\
JointControl & 15.12 & 0.407 & 0.380 & \second{51.62} & \second{630.54} & \second{8.66} & \second{8.23} & \second{37.01} & \second{96.71} & 11.42 & 0.10130 \\
\midrule
CHIME & \best{18.11} & \best{0.526} & \best{0.252} & \best{40.62} & \best{463.96} & \best{8.03} & \best{7.61} & 37.89 & \best{96.73} & \best{4.86} & \best{0.05973} \\
\bottomrule
\end{tabular}
\endgroup

\vspace{2mm}
\begingroup
\captionsetup{type=table}
\centering
\caption{Self-reconstruction on EgoDex, including the initial frame. FID and FVD use complete 41-frame sequences. Orange and yellow backgrounds indicate the best and second-best results respectively.}
\label{tab:egodex_reconstruction}
\footnotesize
\setlength{\tabcolsep}{1pt}
\renewcommand{\arraystretch}{1.16}
\begin{tabular}{@{}p{.18\textwidth}*{11}{>{\raggedleft\arraybackslash}p{\dimexpr(.82\textwidth-22\tabcolsep)/11\relax}}@{}}
\toprule
& \multicolumn{3}{c}{Paired quality} & \multicolumn{2}{c}{Distributional quality} & \multicolumn{4}{c}{Hand agreement} & \multicolumn{2}{c}{Camera} \\
\cmidrule(lr){2-4}\cmidrule(lr){5-6}\cmidrule(lr){7-10}\cmidrule(l){11-12}
Method & PSNR $\uparrow$ & SSIM $\uparrow$ & LPIPS $\downarrow$ & FID $\downarrow$ & FVD $\downarrow$ & JPE $\downarrow$ & VPE $\downarrow$ & L2 $\downarrow$ & Cov. $\uparrow$ & Rot. $\downarrow$ & Trans. $\downarrow$ \\
\midrule
Mask2IV & 22.04 & 0.744 & 0.260 & 48.20 & 614.60 & 8.67 & \second{7.95} & \best{27.55} & 89.62 & 2.50 & 0.00932 \\
Wan-Move & 21.27 & 0.776 & \second{0.210} & 40.88 & 628.64 & 9.91 & 9.33 & 35.67 & \second{95.31} & 3.08 & 0.00888 \\
EgoSim & 19.32 & \second{0.809} & 0.252 & 81.03 & 881.84 & 14.23 & 13.39 & 159.92 & 36.68 & \second{1.63} & 0.00885 \\
Hand2World (5B) & 15.67 & 0.703 & 0.526 & 161.63 & 1451.36 & 8.97 & \best{7.87} & 32.15 & 86.61 & 17.45 & 0.00917 \\
Hand2World$^{*}$ (14B) & 21.30 & 0.773 & 0.219 & 79.31 & 592.60 & 9.93 & 9.39 & 30.85 & 85.13 & 2.17 & 0.00867 \\
JointControl & \second{22.18} & 0.775 & 0.223 & \second{36.45} & \second{427.25} & \second{8.59} & 8.08 & 41.99 & 93.68 & 3.91 & \second{0.00827} \\
\midrule
CHIME & \best{25.74} & \best{0.857} & \best{0.123} & \best{25.06} & \best{350.80} & \best{8.13} & 8.30 & \second{30.12} & \best{96.53} & \best{0.89} & \best{0.00822} \\
\bottomrule
\end{tabular}
\endgroup
\end{figure*}

\begin{figure*}[!t]
\centering
\includegraphics[width=\textwidth]{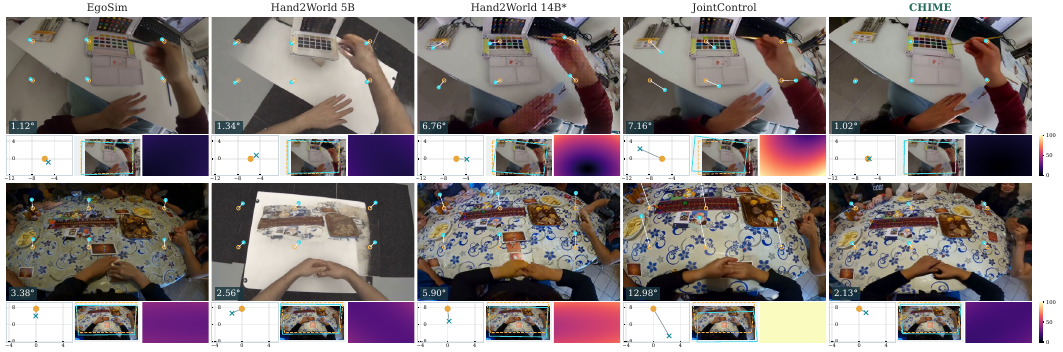}
\caption{Free-camera comparisons for a leftward pan (top, frame 23) and upward tilt (bottom, frame 34). Diagnostics show orientation, view footprints, and rotation-induced pixel offsets (0--100 px). Orange denotes target cameras and cyan interpolated estimates. Frame labels give rotation errors in degrees. Offsets represent projected rays, not image correspondences. $^{*}$Our Hand2World-style variant trained on EgoVid.}
\label{fig:free_camera}
\end{figure*}

\section{Experiments}
\label{sec:experiments}

\subsection{Evaluation Setup}

CHIME is trained for 30,000 steps on approximately 90K EgoVid~\cite{egovid} clips, excluding evaluation source videos. EgoDex~\cite{egodex} is used only for evaluation. We test 88 clips per dataset, each with 41 frames, without visual-quality filtering. Methods share the initial image, text, and source hand and camera geometry, encoded through their supported interfaces.

We compare with Wan-Move~\cite{wanmove}, EgoSim, Mask2IV, the released Hand2World V0.9 (5B), our general-purpose Hand2World-style variant (14B), and JointControl~\cite{zhang2026jointcontrol}. CHIME and Hand2World receive camera poses. EgoSim uses scene conditions rendered along the camera path. JointControl receives joints in camera coordinates and camera intrinsics. Wan-Move receives projected joint tracks, and Mask2IV receives projected hand masks. All methods use the same source timestamps. Mask2IV generates three overlapping 16-frame windows, starting each subsequent window from the generated endpoint.

Metrics include the initial frame and weight clips equally. PSNR, SSIM, and AlexNet LPIPS~\cite{lpips} compare corresponding frames at $240\times432$ after area resizing, without registration. SSIM uses a Gaussian window with standard deviation 1.5. FID~\cite{fid} pools 2,048-dimensional Inception features from all 3,608 frames. FVD~\cite{fvd} uses 400-dimensional pre-softmax I3D features from complete clips, resized to a shorter side of 224 pixels and center-cropped.

WiLoR~\cite{wilor} estimates reference and generated hands at $480\times832$, retaining the highest-confidence detection per side above 0.3 without smoothing. JPE and VPE are per-hand, per-frame PA-MPJPE and PA-MPVPE in millimeters. L2 measures unaligned 2D joint error, and coverage reports matched reference detections. Camera evaluation uses HaWoR's~\cite{hawor} masked DROID-SLAM~\cite{droidslam} backend at 16 shared timestamps, with detected hand boxes and intrinsics but no target poses or depths. We measure initial-camera-relative rotation and camera-center errors, fitting one nonnegative translation scale per clip.

\subsection{Self-Reconstruction Results}

On both EgoVid (Table~\ref{tab:selfreconstruction}) and EgoDex (Table~\ref{tab:egodex_reconstruction}), CHIME leads on PSNR, SSIM, and LPIPS. It also has the lowest FID and FVD and the lowest rotation and translation errors. For detected hands, CHIME has the lowest aligned joint error and the highest detection coverage on both datasets.

The hand metrics rank some methods differently because they measure different properties. L2 measures joint placement in the image, so it is sensitive to viewpoint and hand position. JPE and VPE measure joint and mesh geometry after alignment. On EgoDex, CHIME has the lowest JPE, while the released Hand2World model has the lowest VPE and Mask2IV has the lowest L2.

The insets in Fig.~\ref{fig:chime_qualitative} show the hand, the object it manipulates, and nearby surfaces at the same scale across methods. In the examples shown, CHIME reproduces the hand configuration while retaining the layout and appearance of the interaction region.

\begin{figure*}[!t]
    \centering
    \includegraphics[width=\textwidth]{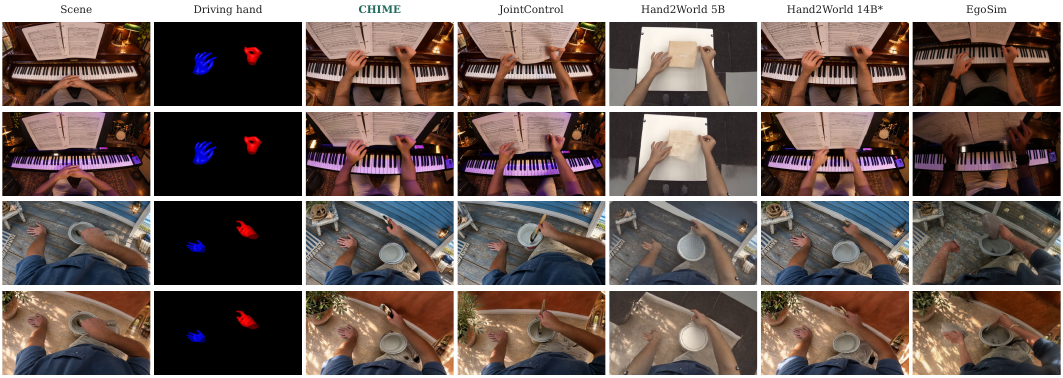}
    \caption{Cross-scene motion transfer with a shared driving sequence across different target scenes. From top to bottom, two piano scenes at frame 10 and two painting scenes at frame 20 are shown. Each row presents the target scene, the driving hand mesh, and the generated frames from all methods. $^{*}$Our general-purpose Hand2World-style variant trained on EgoVid.}
    \label{fig:cross_scene_qualitative}
\end{figure*}

\subsection{Free-Camera Interaction Control}
\label{sec:free_camera}

We evaluate 32 clips, comprising 18 rotations and 14 translations. Target cameras start at the source pose and follow smoothstep trajectories, with pans of $7$--$18.7^{\circ}$, tilts of $5$--$13.6^{\circ}$, and translations of $4$--$15\%$ of initial hand depth.

\begin{table}[!hb]
\centering
\caption{Free-camera control on 32 clips, comprising 18 rotation and 14 translation clips. Results are per-clip macro averages. L2 is in pixels, coverage and PCK are percentages, and rotation error is in degrees. nTrans. is evaluated on the 14 translation clips. Orange and yellow indicate the best and second-best results. }
\label{tab:free_camera}
\scriptsize
\setlength{\tabcolsep}{2pt}
\renewcommand{\arraystretch}{1.15}
\begin{tabular*}{\columnwidth}{@{\extracolsep{\fill}}lrrrrr@{}}
\toprule
& \multicolumn{3}{c}{Hand control} & \multicolumn{2}{c}{Camera control} \\
\cmidrule(lr){2-4}\cmidrule(l){5-6}
Method & L2 $\downarrow$ & Cov. $\uparrow$ & PCK $\uparrow$ & Rot. $\downarrow$ & nTrans. $\downarrow$ \\
\midrule
EgoSim & 69.03 & 75.07 & 53.61 & \second{1.137} & \best{0.211} \\
Hand2World (5B) & \second{21.84} & 93.92 & \second{88.87} & 11.511 & 0.459 \\
Hand2World$^{*}$ (14B) & 54.21 & 83.09 & 67.75 & 3.856 & 0.419 \\
JointControl & 22.71 & \second{94.72} & 87.19 & 8.451 & 0.383 \\
\midrule
CHIME & \best{21.39} & \best{97.19} & \best{89.99} & \best{1.123} & \second{0.370} \\
\bottomrule
\end{tabular*}
\end{table}

We retain the source camera for geometry and depth-scale calibration, preserve hands in the shared reference coordinates, and reproject them into the target view. The initial image, text, requested camera path, and 41 timestamps define a common task. Each method receives conditions through its supported interface. JointControl receives joints reprojected into the target camera.

At $480\times832$, L2 compares WiLoR detections with valid, on-screen projected target joints. Coverage reports matched target joints, and PCK uses a threshold of $5\%$ of the image diagonal, counting missing detections as incorrect. Scores include the initial frame and weight clips equally. Rotation follows the self-reconstruction protocol. For translation clips, nTrans. normalizes scale-aligned camera-center error by target trajectory extent.

CHIME has similar L2 to Hand2World (5B), with higher coverage and PCK (Table~\ref{tab:free_camera}). More requested joints are therefore detected within the error threshold. EgoSim has the lowest normalized translation error. CHIME has lower hand errors and higher coverage and PCK than EgoSim. Figure~\ref{fig:free_camera} shows the estimated orientations and view footprints alongside hand projection errors.

\begin{figure}[!t]
    \centering
    \vspace{-2mm}
    \includegraphics[width=\columnwidth]{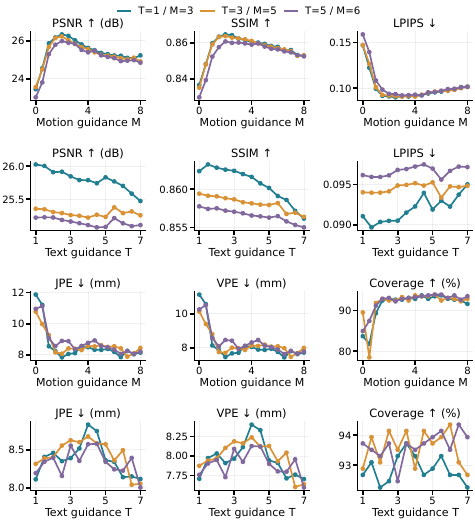}
    \caption{Text and motion guidance sensitivity on six fixed EgoDex clips across 81 configurations. Rows 1 and 3 vary $M$ at fixed $T\in\{1,3,5\}$. Rows 2 and 4 vary $T$ at fixed $M\in\{3,5,6\}$. We use one checkpoint and seed at $240\times432$ for 41 frames, including the initial frame. Scores are clip averages, and hand errors use matched detections.}
    \label{fig:cfg_sensitivity}
    \vspace{-2mm}
\end{figure}

\subsection{Cross-Scene Motion Transfer}
\label{sec:cross_scene}
\begin{table}[!t]
\centering
\caption{Cross-scene motion transfer on 64 pairs from 16 drivers. JPE and VPE are in millimeters, coverage is a percentage, and Rot. is in degrees. Hand errors use the 59 pairs with shared detections. Camera estimates are available for all 64 pairs. Orange and yellow indicate the best and second-best results. $^{*}$Our general-purpose Hand2World-style variant.}
\label{tab:cross_scene}
\scriptsize
\setlength{\tabcolsep}{1pt}
\renewcommand{\arraystretch}{1.15}
\begin{tabular*}{\columnwidth}{@{\extracolsep{\fill}}lrrrrr@{}}
\toprule
Method & DOVER $\uparrow$ & JPE $\downarrow$ & VPE $\downarrow$ & Cov. $\uparrow$ & Rot. $\downarrow$ \\
\midrule
EgoSim & 0.5302 & 12.81 & 12.19 & 70.76 & 4.41 \\
Hand2World (5B) & 0.5500 & \second{8.88} & \second{8.38} & 95.38 & \second{4.18} \\
Hand2World$^{*}$ (14B) & 0.4475 & 10.73 & 10.25 & 81.35 & 8.41 \\
JointControl & \best{0.6853} & 8.89 & 8.39 & \second{98.43} & 11.00 \\
\midrule
CHIME & \second{0.6675} & \best{8.70} & \best{8.25} & \best{98.49} & \best{3.49} \\
\bottomrule
\end{tabular*}
\end{table}

We transfer 16 driving interactions to four scenes each, yielding 64 pairs. Target scenes change backgrounds, materials, and surrounding objects while approximately preserving contact layouts. Methods share target images and driving sequences through their respective interfaces. Each driver retains the same hand and camera trajectories across scenes. We generate 41 frames with seed 42, using $T=1$ and $M=6$ for CHIME and the existing baseline configurations.

Table~\ref{tab:cross_scene} reports DOVER~\cite{dover}, aligned hand errors, coverage, and rotation error on this test set, retaining all four scenes per driver. DOVER uses its released sampler and fusion rule at $480\times832$. Hand errors use detections shared across methods in 59 pairs, while coverage and camera errors use all 64. Metrics include the initial frame.

CHIME has the lowest joint, mesh, and rotation errors and the highest detection coverage. It ranks second on DOVER, which scores perceptual video quality independently of the requested hand and camera trajectories.

Figure~\ref{fig:cross_scene_qualitative} shows the same piano and painting actions in different versions of each scene. The hand configuration is preserved across changes in the instruments, materials, and surroundings.

\subsection{Ablation Study}
\label{sec:ablation}
\begin{table}[!t]
\centering
\caption{Ablations at $240\times432$ for 41 frames. All variants retain hand conditioning. Injection comparisons use generation loss alone, with $^{\dagger}$ as their dynamic-PE baseline. JPE is in millimeters, rotation in degrees, and translation in scale-aligned annotation units.}
\label{tab:ablation}
\scriptsize
\setlength{\tabcolsep}{1pt}
\renewcommand{\arraystretch}{1.22}
\begin{tabular*}{\columnwidth}{@{\extracolsep{\fill}}lrrrrr@{}}
\toprule
Variant & PSNR $\uparrow$ & LPIPS $\downarrow$ & JPE $\downarrow$ & Rot. $\downarrow$ & Trans. $\downarrow$ \\
\midrule
\rowcolor{black!5}
\multicolumn{6}{@{}l}{\hspace{3pt}\textbf{A. Control and scene prediction}} \\
w/o camera compensation & 22.435 & 0.1673 & 10.007 & 1.780   & 0.00901 \\
w/o scene motion & 24.113 & 0.1319 & 9.006 & 1.651 & 0.00885 \\
\midrule
\rowcolor{black!5}
\multicolumn{6}{@{}l}{\hspace{3pt}\textbf{B. Injection mechanism}} \\
Feature residual & 22.393 & 0.1652 & 9.208 & 1.707 & 0.00875 \\
Motion cross-attention & 22.220 & 0.1699 & 10.106 & 1.882 & 0.00928 \\
\midrule
\rowcolor{black!5}
\multicolumn{6}{@{}l}{\hspace{3pt}\textbf{C. Supervision design}} \\
w/o motion supervision$^{\dagger}$ & 22.886 & 0.1623 & 9.161 & 1.690 & 0.00849 \\
w/o local interaction design & 22.691 & 0.1598 & 9.231 & 1.599 & 0.00804 \\
\midrule
\textbf{CHIME (full)} & 24.043 & 0.1347 & 8.789 & 1.549 & 0.00718 \\
\bottomrule
\end{tabular*}
\end{table}

\begin{figure}[!t]
    \centering
    \includegraphics[width=\columnwidth]{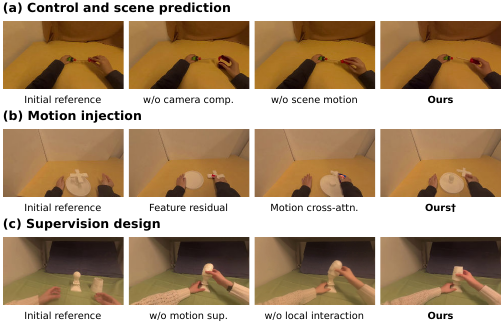}
    \caption{Selected qualitative ablations of (a) camera compensation and scene motion, (b) motion injection, and (c) supervision design. Each row shows the initial reference and selected output frames. CHIME uses dynamic positional encoding. The $\dagger$ marks variants trained with generation loss alone for the motion-injection comparison.}
    \label{fig:ablation_qualitative}
\end{figure}

Table~\ref{tab:ablation} evaluates all variants on the same 24 EgoDex clips at $240\times432$ with 41 frames, 50 sampling steps, $T=1$, $M=6$, and seed 42.

Hand and camera errors increase when we remove camera compensation. Adding scene prediction reduces both errors compared with camera-only warping, though the camera-only variant has better paired reconstruction scores.

With generation loss alone, dynamic PE improves all five metrics over feature residuals and motion cross-attention. Dynamic PE uses scene motion to update where reference tokens participate in attention, keeping their appearance features intact.

Adding intermediate motion supervision improves reconstruction and control. When we remove hand-region reweighting and local rigidity relaxation together, reconstruction, hand agreement, and camera accuracy all worsen.

\paragraph{Guidance sensitivity.}
As $M$ increases, reconstruction, hand agreement, and detection coverage initially improve (Fig.~\ref{fig:cfg_sensitivity}). At higher values, the hand metrics level off and reconstruction worsens. Increasing $T$ lowers PSNR and SSIM in most settings, with mixed effects on LPIPS and hand errors. We use $T=1$ and $M=6$ in the main experiments.

\section{Limitations}
\label{sec:limitations}

Errors in depth, camera poses, or hand trajectories can misalign the projected hand joints and reference tokens, particularly during occlusion or rapid motion. CHIME represents only surfaces visible in the initial image. When a large camera movement or object rotation reveals a new surface, the video generator must synthesize its appearance from its learned prior.

Cross-scene transfer assumes that the new object can be manipulated along roughly the same contact path. If its shape, size, or position changes too much, the supplied trajectory can miss the object or pass through it. The displacement field has no explicit model of object identity, contact, or physical dynamics. Adapting the hand trajectory to the target object's geometry could expand the range of compatible scenes.

Our evaluation covers 41-frame clips and a fixed set of scene variations and camera paths. Whether CHIME can preserve object state over longer interactions remains untested. Updating the reference representation as new surfaces appear is one way to study longer sequences.

\section{Conclusion}
\label{sec:conclusion}

CHIME generates egocentric video from 3D hand trajectories and a target camera path. It predicts how the hands move scene points in a shared reference frame, projects those points into the target view, and updates the positional encodings of the reference tokens. This gives the video generator access to the reference appearance at locations that reflect both interaction and camera motion.

On EgoVid and EgoDex, CHIME improves paired reconstruction, aligned joint accuracy, and camera alignment. The cross-scene and free-camera tests show how well the supplied hand motion is reproduced when the scene or camera path changes. The ablations show that updating reference-token positions and supervising the displacement field both contribute to these results.

\clearpage
\section*{LLM Usage Statement}
We used OpenAI ChatGPT and Codex to assist with literature searches, technical discussions, manuscript drafting and editing, code development and debugging, experiment execution, and evaluation and visualization scripts. OpenAI GPT Image was used to create target-scene images for cross-scene transfer experiments. 

\appendix
\section*{Supplementary Material}

\section{Implementation Details}
\subsection{Training data and model}
All CHIME experiments use models trained exclusively on EgoVid for 30,000 steps. The training candidate pool contains 90,111 clips from 4,525 source videos. We exclude source videos listed in the evaluation split before sampling training clips. The 88 EgoVid evaluation clips come from 71 source videos, none of which occur in the training pool. EgoDex is used only for evaluation, with 88 clips drawn from its test partition.

EgoVid hand joints and camera trajectories come from the existing HaWoR~\cite{hawor} annotations, with intrinsics recovered from their focal-length and image-size metadata. EgoDex provides native hand and camera transforms and camera intrinsics in its HDF5 annotations. We retain EgoDex joints with confidence at least 0.7. DA3~\cite{da3} estimates initial-frame scene depth.

The backbone is Wan2.1-I2V-14B-480P with 40 Transformer blocks and hidden width 5,120. The 12-block scene predictor has 209,000,451 parameters, width 1,024, and 16 heads. Training clips contain 41 frames at $480\times864$.

We train with 16 processes and one clip per process. With no gradient accumulation, the effective batch size is 16. We use AdamW with weight decay 0.01 and bfloat16 model computation. Rank-32 LoRA adapters use scaling factor 32. Text and hand conditions are independently dropped with probability 0.1.

The saved configuration sets the backbone-adapter learning rate to $10^{-4}$. The hand encoder, hand-attention branches, and scene predictor share a second parameter group with rate
\[
\eta_h(s)=\min\{2\times10^{-4}a(s),\,4\times10^{-5}\},
\]
where $a(s)$ rises linearly from zero to one over 100 steps, then follows cosine decay to zero at step 40,000. The backbone-adapter rate remains constant. The schedule horizon is 40,000 steps, and the evaluated models are taken at step 30,000.

\subsection{Ablation inference}
All ablation variants are evaluated on the same 24 EgoDex clips at $240\times432$ with 41 frames, seed 42, text guidance 1, and motion guidance 6. Inference uses the flow DPM multistep scheduler with 50 steps and shift 5. Evaluation includes the initial frame.

\section{Baseline Conditioning}
All methods use the same source timestamps. Camera and hand geometry are converted to each model's input representation, as summarized in Table~\ref{tab:conditioning}. For free-camera evaluation, the requested camera replaces the recorded camera in these conversions after source geometry calibration.

\begin{table}[t]
\centering
\small
\setlength{\tabcolsep}{4pt}
\caption{Geometry inputs used for baseline evaluation. Initial images and text are shared across methods.}
\label{tab:conditioning}
\begin{tabular}{@{}lp{0.60\columnwidth}@{}}
\toprule
Method & Geometry input \\
\midrule
CHIME & Reference-frame hand joints and camera poses \\
Hand2World & Hand mesh controls and camera geometry \\
EgoSim & Hand skeletons and camera-rendered scene conditions \\
JointControl & Camera-coordinate hand joints and intrinsics \\
Wan-Move & Projected hand-joint tracks and visibility \\
Mask2IV & Projected hand masks \\
\bottomrule
\end{tabular}
\end{table}

\section{Depth Scale and Cross-Scene Geometry}
DA3 predicts depth for the initial image. To calibrate scale, we sample every fourth driving frame and process those frames with their source camera poses and intrinsics. This aligns the sequence depths to the scale of the supplied camera extrinsics. Let $D_s$ denote monocular depth of the driving first frame and $D_r$ the first-frame depth from this aligned sequence. Over finite, positive depths, the scale is
\[
\alpha=\operatorname{median}_{\mathbf u}\frac{D_s(\mathbf u)}{D_r(\mathbf u)}.
\]
Hand positions and camera translations are multiplied by the same $\alpha$, while camera rotations are unchanged. The implementation uses unit scale when source translation is negligible.

When the target image changes, we estimate its depth separately. We still calibrate scale using depths from the original driving image and sequence. The target image is resized to the generation canvas and uses the transformed driving intrinsics. This protocol assumes compatible contact layouts and inherited target-camera intrinsics.

For free-camera generation, the source poses are retained during calibration. The requested target poses replace them only afterward, and their translations receive the same scale as the hands. The target first pose matches the source first pose to preserve the conditioning view. Projection uses the inverse target camera-to-reference transform.

\section{Local Interaction Supervision}
For each valid scene correspondence, a Gaussian proximity weight is computed from distance to valid projected hand joints. The distance is the minimum of the initial-endpoint and current-endpoint distances, with radius $64W/864$ pixels at image width $W$. Correspondence and photometric objectives average a globally normalized loss and a separately normalized proximity-weighted loss with equal weights. If no local support exists, the global loss is used alone.

Rigidity uses horizontal and vertical neighbors on the scene-token grid. It compares their distances before and after displacement, normalized by reference depth scale. We assign each point with proximity weight $q$ a rigidity weight of $1-0.9q$. Each edge takes the smaller of its two endpoint weights. We exclude edges with invalid endpoints. This reduces the rigidity penalty near the hands on the same scene-token grid.

\clearpage
{\small
\bibliographystyle{ieeenat_fullname}
\bibliography{main}
}
\end{document}